\pdfoutput=1
\documentclass[11pt]{article}
\usepackage[preprint]{acl}
\usepackage{times,latexsym}
\usepackage[T1]{fontenc}
\usepackage[utf8]{inputenc}
\usepackage{microtype,inconsolata}
\usepackage{amsmath,amssymb,amsthm,booktabs,array}
\usepackage{graphicx,float}
\newtheorem{theorem}{Theorem}
\newtheorem{proposition}[theorem]{Proposition}

\theoremstyle{definition}

\newcommand{\E}{\mathbb E}
\newcommand{\R}{\mathbb R}

\newcommand{\range}{\operatorname{range}}
\newcommand{\rank}{\operatorname{rank}}

\title{Content or Position? How Task Sharing Changes\\ State Tracking Inside Language Models}
\author{
	\textbf{Xin Zhang},
	\textbf{Ruoyu Xu}\thanks{Equal contribution.},
	\textbf{Hanyao Zeng}\footnotemark[1],
	\textbf{Victor S. Sheng}
	\\
	Department of Computer Science, Texas Tech University
	\\
	\small{\textbf{Correspondence:} \href{mailto:xin.zhang@ttu.edu}{xin.zhang@ttu.edu}}
}
\hypersetup{pdftitle={Content or Position? How Task Sharing Changes State Tracking Inside Language Models},pdfauthor={Xin Zhang, Ruoyu Xu, Hanyao Zeng, Victor S. Sheng}}
\begin{document}
	\maketitle
	\begin{abstract}
Training often groups questions sharing a fact, and the model answers them all correctly. However, is the model looking for the fact, or where it usually appears? If the latter, the model still answers ordinary test questions correctly but fails once the fact is moved. We fix a target question asking who holds an object and vary the ratio of auxiliary questions about this object to those about another. We keep the meaning of possession constant and measure how replacing its representation at each layer changes the target answer. We prove that identical predictions, losses, and training gradients can accompany opposite changes in these effects, and derive their response to the training schedule. Experiments train seven pretrained language models from four families in this way on two state-tracking tasks. All trained models answer the target question correctly, yet the positions and layers where they read the fact change in model-specific directions. If the training data always place the fact in one position and all auxiliary questions ask about it, the model relies on that position. It errs more often when the fact is written elsewhere. Our framework links task selection during training to a testable change in internal computation.
	\end{abstract}
	
\section{Introduction}
For a language model to understand a narrative, it needs to track object states \citep{kim2023entity}. During training, related tasks are often grouped so that they help each other \citep{fifty2021groupings}. When several questions require knowing who holds an object, training them together seems to help the model track this fact better. However, if the training data always place this fact in one position, the model can get the answer right by reading that position. When the data do not vary enough, transformers learn this shortcut \citep{kawata2025shortcut}. Such a model will answer ordinary test questions correctly but fail if the fact's position changes. Will having more questions share the same fact lead the model to search for this fact more often, or for its usual position?

Ordinary test accuracy does not answer this question. Models trained under different conditions may all answer correctly, but their internal computations differ. A probe can read who holds the object at several layers, but it does not explain which representations are used in later computation \citep{elazar2021amnesic}. Therefore, we examine a fixed semantic intervention. We take a story with a different holder, and at a selected layer, we replace the states of a set of token positions with their values in that story, then measure the change in the answer. Repeating this operation at each layer yields a curve of the intervention's causal effect. Comparing these curves across controlled training conditions shows the impact of task selection.

These training conditions all use the same target question about who holds the target object. There are two types of auxiliary questions, each about an attribute of an object's holder given in the story. When auxiliary questions ask about the target object, they share the same fact as the target question. When asking about another independently tracked object, they do not. Each condition only changes the proportion of auxiliary questions about the target object. Question types, label balance, and training budget remain unchanged. We call changing this proportion a training intervention. It gives task sharing a concrete meaning without imposing a layer or subspace on training. During evaluation, all conditions use the same semantic intervention, and it always changes who holds the target object.

Existing work has linked task gradients with task transfer \citep{fifty2021groupings}, explained competition between pathways in gated networks \citep{saxe2022race}, and investigated how data distribution determines which algorithm transformers use \citep{kawata2025shortcut}. Recent data attribution work has also altered the emergence of interpretable units \citep{chen2026mechanistic} by modifying training samples. These results prompt us to generalize the question in the first paragraph. What changes during training can alter the effect of a given semantic intervention, and what aspects of the training trajectory determine the direction of this change?

We first explain why ordinary training measurements are insufficient. We construct two residual networks with identical predictions, losses, and parameter gradients throughout training for each task mixture. Both networks perfectly encode the same semantic variable at two layers. However, increasing task sharing shifts the relative intervention effect toward opposite layers in the two networks. Even with complete records of behavior and gradients on natural tasks, this shift's direction remains undetermined. The downstream response to the semantic intervention provides the information missing from these records.

Next, we compute the derivative of the trained model's intervention effect with respect to task weights along a finite training trajectory, that is, how much the effect changes when the weight of auxiliary questions about the target object changes slightly in one update. This derivative consists of three parts. The change in weight first alters the current update, subsequent updates propagate this change, and the final intervention measurement transforms it into a change in causal effect. This generalizes the standard method of differentiating through optimization \citep{franceschi2017hyper} to a precisely defined layerwise intervention outcome. The same derivative also describes how layerwise effects can change when task weights are altered, provided the model's logits remain constant on a fixed set of inputs. Appendix~\ref{app:preserve} proves the necessary and sufficient condition for these changes.

Our evaluation applied the same training intervention to seven pretrained language models across four families, with three random seeds per condition. Two tasks were used, one consisting of stories of two people exchanging objects, and the other the box task of \citet{kim2023entity}. The trained models answered the target question correctly under every condition, so accuracy did not differentiate between conditions, but layerwise state replacement did. The positions and layers from which the answer is read change with the training conditions, and the direction of this change differs across models. We also found a pattern in the training data that determines how sharing works. When the target fact always appears in a fixed position, fully shared auxiliary tasks make most models' answers depend on that position. Once the fact is written elsewhere, these models are more likely to answer incorrectly. When the position is not fixed, the answer follows the fact under each condition.

\section{Related Work}
\paragraph{Training tasks and internal computation.}
Task affinity methods estimate whether an update for one task decreases another task's loss \citep{fifty2021groupings}. In gated deep linear networks, pathway competition explains how shared representations are learned \citep{saxe2022race}. For transformers, joint attention and MLP dynamics explain aspects of hierarchical learning \citep{tian2024joma}, and a two-layer analysis links attention gradients to the recovery of latent causal structure \citep{nichani2024causal}. Data diversity also allows models to choose induction heads over position-based shortcuts \citep{kawata2025shortcut}. We study another dependent variable, the causal effect of replacing a specific semantic component at each layer. Our separation result keeps natural task gradients identical, but the response of this measurement changes.

\paragraph{Training data and mechanism changes.}
Influence functions link training samples to predictions \citep{koh2017influence}. The trajectory-based approach does not assume that training converges to a convex optimum and still tracks each sample's effect \citep{hara2019cleansing}. Mechanistic data attribution extends this goal to interpretable units and examines data deletion and augmentation during training \citep{chen2026mechanistic}. Cross-checkpoint feature analysis measures concept emergence and rotation during pretraining \citep{ge2026evolution}. Layerwise fine-tuning analysis compares information, geometry, and optimization measurements \citep{zhao2026layer}. Influence-based attribution starts from a selected unit and asks which training samples affect it. Our paired comparison starts from a specified semantic question and allows its representation to differ across trained models. Replacement positions and donor prompts are fixed, so even if no neuron has a stable interpretation across models, the same measurement is compared. Our training intervention alters a known relationship between tasks. Our outcome is a held-out semantic replacement effect. We use existing optimization sensitivity to describe how this outcome changes with the training schedule.

\paragraph{Semantic interventions.}
Interchange interventions test whether neural representations support the behavior of specified causal variables \citep{geiger2024alignments,geiger2025causal}. How such interventions are interpreted depends on the chosen representation, replacement, and outcome \citep{zhang2024patching}. A successful replacement may also activate a pathway that natural computation does not use \citep{makelov2024illusion}. We replace the complete states of a group of positions, so no subspace is selected, and use a donor that changes the other object as a control. The box task comes from \citet{kim2023entity}. On this task, \citet{prakash2024finetuning} report that fine-tuning preserves and enhances the existing entity-tracking mechanism. We compare training conditions under one fine-tuning process. Concurrent work measures the state omitted by a decodable concept \citep{anonymous2026completion} and the gap between local tests and intermediate fact reuse \citep{anonymous2026reuse}. These studies evaluate fixed interpretations. We examine the response of a fixed semantic measurement to training variations.

\section{Training Conditions and Semantic Effects}
\subsection{A fixed meaning across training conditions}
Let $x$ be a prompt, let $z(x)\in\{0,1\}$ specify the current holder of a target object, and let $n(x)\in\{0,1\}$ specify the holder of an independent object. A query selects a person with bit $q(x)$. A target answer is affirmative exactly when $z(x)=q(x)$. An auxiliary question concerns the holder's team or access permission. Its shared version depends on $z$, and its independent version depends on $n$. The person-to-team and person-to-permission mappings are given in the prompt.

Update $t$ has a target batch and two matched auxiliary versions with losses $\mathcal L_{t,T}$, $\mathcal L_{t,S}$, and $\mathcal L_{t,I}$, where $T$, $S$, and $I$ denote target, shared, and independent. A schedule $\lambda\in[0,1]^K$ defines
\begin{equation}
	\begin{aligned}
		\mathcal L_t(\theta,\lambda_t)
		={}&\tfrac12\mathcal L_{t,T}(\theta)\\
		&+\tfrac{\lambda_t}{2}\mathcal L_{t,S}(\theta)
		+\tfrac{1-\lambda_t}{2}\mathcal L_{t,I}(\theta).
	\end{aligned}
	\label{eq:loss}
\end{equation}
Here $\theta$ contains the trainable parameters. Binary schedules choose one auxiliary version at each update. In the experiments, $\alpha$ is the fraction of shared auxiliary batches, with $\alpha\in\{0,0.5,1\}$. The continuous schedule permits differentiation with respect to $\lambda$ between discrete experimental conditions. Interpolated schedules only appear in the derivation and are used to connect two experimental conditions so that the difference between the two conditions can be related to the derivative with respect to $\lambda$.

Let $s_t$ contain $\theta$ and any optimizer state. Once the seed is fixed, training becomes a deterministic sequence
\begin{equation}
	s_{t+1}=\Psi_t(s_t,\lambda_t),\, s_0\text{ fixed}.
	\label{eq:update}
\end{equation}
Any momentum, adaptive scaling, and learning-rate scheduling are contained in $\Psi_t$, one optimizer step on $\mathcal L_t$. Derivatives below are for smooth real-arithmetic updates within a neighborhood with fixed optimizer branches. This representation also applies to low-rank adaptation, where the frozen backbone is part of $\Psi_t$ and $\theta$ contains only adapter parameters.

\subsection{The intervention being compared}
A decoder has $L$ blocks. At layer $\ell\in\{1,\ldots,L\}$ and token position $p$, let $h_{\ell,p}(x)\in\R^d$ denote the residual vector after that block. A base prompt $b$ and a semantic donor $a$ with $z(a)\ne z(b)$ have the same number of tokens, so each position of one corresponds to a position of the other. Let $\Pi$ be a group of token positions, such as the tokens of one sentence or the last position. The groups and the evaluation pairs are shared across training conditions.

After block $\ell$, the replacement gives the positions in $\Pi$ their donor states,
\begin{equation}
	\widetilde h_{\ell,p}(a,b)=
	\begin{cases}
		h_{\ell,p}(a), & p\in\Pi,\\
		h_{\ell,p}(b), & p\notin\Pi.
	\end{cases}
	\label{eq:patch}
\end{equation}
The remaining blocks then run unchanged and compute the answer. The counterfactual label $y^{\mathrm{cf}}_{a,b}$ uses the donor's $z$ and the base's query and other task variables. It is determined by the task specification.

For an answer $y$, write $m^{\mathrm{nat}}_{s}(y\mid b)$ for the logit of $y$ minus the logit of the other permitted answer on the unmodified base prompt, and $m^{\ell,\Pi}_{s}(y\mid a,b)$ for the same margin after replacement. For a fixed weighted finite set of evaluation pairs, define the replacement effect
\begin{equation}
	\begin{aligned}
		e_{\ell,\Pi}(s)=\E_{a,b}\bigl[&
		m^{\ell,\Pi}_{s}(y^{\mathrm{cf}}_{a,b}\mid a,b)\\
		&-m^{\mathrm{nat}}_{s}(y^{\mathrm{cf}}_{a,b}\mid b)\bigr].
	\end{aligned}
	\label{eq:effect}
\end{equation}
A positive effect means the margin shifts toward the answer required by the copied fact. We collect selected coordinates as $e(s)\in\R^J$. This is an intervention response, not the number of layers storing the fact. The same fact can persist across multiple layers, so the effects in \eqref{eq:effect} need not add across layers or groups. The experiments also used another intervention, where a group of positions could not directly access the donor's changed tokens. Its effects are defined by the same margin difference, and Proposition~\ref{prop:response} holds for them without modification.

A control clarifies what this result means. The semantic donor changes $z$. A nuisance donor changes $n$, keeping $z$ and the correct target answer unchanged. Its effect still uses the semantic donor's counterfactual label. Therefore, a positive nuisance effect indicates an unintended shift toward that answer.

\section{What Training Measurements Determine}
\subsection{Identical learning can hide opposite layer shifts}
Natural predictions and task gradients are useful measurements of transfer. However, they cannot determine how effective a particular intervention will be when the task mixture changes.

\begin{theorem}[Opposite responses under identical training]\label{thm:separation}
	There are two residual networks, with the same scalar trainable parameter and the same initialization, whose natural predictions, task losses, and trainable-parameter gradients agree at every parameter value. Both represent the same binary semantic variable exactly at an early and a late boundary between blocks. Under gradient flow with a constant task mixture, increasing the shared-task fraction at any finite positive training time increases the early-minus-late semantic effect in one network and decreases it in the other. Their target classifications are correct throughout these training trajectories.
\end{theorem}

This construction uses independent signed variables $\zeta,\nu\in\{-1,1\}$ and a signed query $\chi$, the $\pm1$ forms of $z$, $n$, and $q$. Target and shared-task labels are $\chi\zeta$, and the independent-task label is $\chi\nu$. The trainable scalar is $\vartheta$. Regardless of how the shared fraction changes, both networks can only be affected by changing $\vartheta$. They give the same natural target and shared-task logit $\vartheta\chi\zeta$, and the same independent-task logit $-\vartheta\chi\nu$. Half-squared-error losses in~\eqref{eq:loss} give
\begin{equation}
	\mathcal L_\alpha(\vartheta)=\tfrac12\vartheta^2-\alpha\vartheta+\tfrac12.
\end{equation}
In training time $\tau$, gradient flow gives $d\vartheta/d\tau=-\mathcal L_\alpha'(\vartheta)=\alpha-\vartheta$, so from $\vartheta(0)=1/2$ the solution is
\begin{equation}
	\vartheta(\tau)=\alpha+(1/2-\alpha)\exp(-\tau).
	\label{eq:scalar}
\end{equation}
For any finite $\tau>0$, $\vartheta(\tau)>0$, so the target logit's sign is correct.

The two networks in the theorem are constructed as follows (for the complete construction, see Appendix~\ref{app:separation}). The input first reaches the early boundary, passes through a fixed transport block, then reaches the late boundary, and finally reaches the readout. Inside each network, besides the inputs $\zeta$, $\nu$, and $\chi$, there is a site $c$ specifically for storing the holder of the target object, corresponding to the name's token position in the language models, and another site $r$, which is normally 0. The transport block rewrites $c$ according to $\zeta$ and records the difference between the incoming $c$ and $\zeta$ in $r$. The replacement only changes site $c$. The two networks differ only in the way they read out the answer. When $c$ and $\zeta$ do not match, a correction is added to the logit. This correction is the same in magnitude but opposite in sign between the two networks. Under natural inputs, $c$ always equals $\zeta$, and the correction is zero, so the two networks behave exactly the same, but their replacement effects can change in opposite directions as the shared fraction grows.

This result illustrates how task sharing alters the effect of an intervention. The two systems start with equal intervention contrasts, undergo indistinguishable natural training, and then change in opposite directions. In both networks, $\zeta$ remains exactly decodable from site $c$. Identity blocks place the two boundaries at any ordered depths without affecting the argument. Therefore, a training explanation must include the downstream intervention response. This cannot be provided solely by the target-task gradient direction.

\subsection{Response along a finite training trajectory}
So, after training, how does the intervention effect depend on the auxiliary weights $\lambda_t$ at each step? 

For a fixed schedule, define
\begin{equation}
	A_t=D_s\Psi_t(s_t,\lambda_t),\,
	b_t=\partial_{\lambda_t}\Psi_t(s_t,\lambda_t).
\end{equation}
Here, $A_t$ indicates how the updated state $s_{t+1}$ changes when the state $s_t$ before the update changes slightly. $b_t$ indicates how $s_{t+1}$ changes when $s_t$ remains unchanged and only $\lambda_t$ is changed.

\begin{proposition}[Finite-training response]\label{prop:response}
	Suppose the updates and the intervention outcome $e$ are continuously differentiable near a schedule $\lambda$. Then $V=D_\lambda e(s_K)\in\R^{J\times K}$ has columns
	\begin{equation}
		V_{\cdot,t}=D_s e(s_K)A_{K-1}\cdots A_{t+1}b_t,
		\label{eq:response}
	\end{equation}
	where an empty product is the identity. If these conditions hold along a path $\lambda(\gamma)$ between two schedules,
	\begin{equation}
		\begin{aligned}
			&e(s_K(\lambda(1)))-e(s_K(\lambda(0)))\\
			&\hspace{1em}=\int_0^1 V(\lambda(\gamma))\lambda'(\gamma)\,d\gamma.
		\end{aligned}
		\label{eq:finitecontrast}
	\end{equation}
\end{proposition}

The chain rule behind~\eqref{eq:response} is the standard finite-trajectory hypergradient \citep{franceschi2017hyper}, as proven in Appendix~\ref{app:response}. Here, its outcome is the effect of a fixed intervention on the trained model. In~\eqref{eq:response}, the first factor evaluates this outcome, the product records subsequent learning, and the last factor is the change from altering $\lambda_t$. This distinguishes the quantity of interest from task affinity, which measures the impact on another task's loss on natural inputs.

For gradient descent with learning rate $\eta_t$, the optimizer state is $\theta_t$, and
\begin{equation}
	\begin{aligned}
		A_t&=I-\eta_t\nabla_\theta^2\mathcal L_t, \\
		b_t&=-\tfrac{\eta_t}{2}
		(\nabla_\theta\mathcal L_{t,S}-\nabla_\theta\mathcal L_{t,I}).
	\end{aligned}
\end{equation}
Whether the shared and target gradients align only affects the impact of $b_t$ on the target loss. Therefore, even if their directions align, the direction in which a layerwise effect changes with task sharing still depends on subsequent updates and the derivative of the intervention outcome. 

$V$ is the derivative obtained by treating the auxiliary weights as continuous, while $\alpha$ only takes the values 0, 0.5, and 1, corresponding to three binary schedules. The difference between any two is linked to $V$ along a path by the integral in~\eqref{eq:finitecontrast}. Therefore, sweeping $\alpha$ reveals the response to task sharing without estimating the entire matrix $V$. Appendix~\ref{app:preserve} uses $V$ to illustrate which effect changes are possible when a fixed set of natural logits remains constant.

\section{Experimental Design}
\subsection{Two tasks}
The first is a two-person task. Each story involves two people and two objects. Two sentences state who initially holds each object. Then come one to three steps, each stating whether each object's holder stays the same or changes to the other person. The story then states each person's team and room access. The target question asks if a specified person holds the target object. Two types of auxiliary questions ask if the holder of an object belongs to a specified team or can enter a specified room. Shared auxiliary questions concern the target object, while independent ones concern the other object. In half of the training groups, the words \textit{key} and \textit{coin} exchange roles, so the words alone do not identify the target. In every training prompt, the sentence about the target object precedes the sentence about the other object.

The second is the box task of \citet{kim2023entity}. The first sentence lists the contents of twelve boxes, followed by one operation per line. We retained the original task's operations of moving, removing, and adding objects, and added an operation that swaps the entire contents of two boxes. The key and the coin appear only in the first sentence and move only when their boxes are swapped. The target question asks whether the key is in a specified box. Auxiliary questions ask whether the key or the coin is in a red box or in the north room, with box colors and rooms given in the prompt. The box containing the key acts as $z$. Each story also carries the contents of a second box through the same number of swaps, and the question asks about the final box of one of the two paths. Therefore, no single sentence provides the answer.

The box task has two versions, differing only in the key's starting position. In the fixed version, the key is always the first object listed in the first box. In the random version, the key's initial box is randomly selected. In the fixed version and in the two-person task, the target fact is always written at the same position of a training prompt. This regularity does not exist in the random version.

Each update uses eight target examples and eight auxiliary examples. All three conditions of a seed use the same target examples in the same order. Their auxiliary scenes, question types, and answer counts are paired, and only the queried object differs. The shared fraction $\alpha$ is the fraction of updates whose auxiliary questions concern the target object. This design fixes the number of target examples and changes how much auxiliary supervision depends on the target variable.

\subsection{Models and optimization}
We trained nine instruction-tuned models from four families with the same configuration. They are Llama 3.2 1B and 3B, Llama 3.1 8B, Ministral 3 3B and 8B, Granite 4.0 1B and Micro, and Gemma 3 1B and 4B. The backbone was frozen in bfloat16 precision. A rank-eight LoRA adapter \citep{hu2022lora} with a scaling parameter of 16 covered the four attention projections and three MLP projections of each decoder block, with zero dropout. We used AdamW with a peak learning rate of $10^{-4}$, zero weight decay, linear warmup followed by cosine decay, and gradient clipping at norm one. The two-person task was trained for 400 updates, with 20 warmup updates and a maximum length of 512 tokens. The box task had longer prompts and was trained for 800 updates, with 40 warmup updates and a maximum length of 1024 tokens. We trained three seeds for each model, task version, and shared fraction. All three conditions of a seed started from the same adapter initialization. All prompts used the model's chat template.

\subsection{Measurements}
All measurements used the final checkpoint and stories not seen in training. A donor prompt changes one fact of the initial state. In the two-person task, it changes the name of the queried object's first holder to the other person. In the box task, it swaps the key with an object in the first box of the second path. Both changes flip the correct answer. The total effect of an item is the change in the answer's logit difference when all positions receive their donor states. Each effect we report is divided by this total effect. An item enters a model's measurement only if the model answers both the base and donor prompts correctly and the total effect is at least one logit.

\paragraph{Layer profile.}
We divide the positions of a prompt into groups, including the changed name, the rest of its sentence, the sentence about the other object, the steps, the rules, the question, the output instruction, and the last position. For each group and each layer, we perform the replacement in~\eqref{eq:patch} and record its share of the total effect. Two layers summarize a profile. The hand-off layer of the name is the last layer where replacing the name position still carries at least half of the effect. The arrival layer of the last position is the first layer where replacing that position carries at least half of the effect. In the box task, the hand-off layer refers to the first sentence in place of the name. Appendix~\ref{app:measurement} lists the groups and gives precise definitions.

\paragraph{Direct reading.}
Starting from the donor prompt, we let one group of positions after the changed name attend to that name with the keys and values of the base prompt in every layer, while all other computation stays unchanged. The share of the effect that disappears is the part that this group reads directly from the name.

\paragraph{Changed positions.}
Two types of test prompts change where the target fact is written. In the two-person task, we swap the two sentences stating the initial holders and keep everything else unchanged. We only record the accuracy on stories where the two objects are initially held by different people, because when the two objects are initially held by the same person, the model would get the same name even if it read the wrong sentence, and it could still answer correctly. We also change the name in each of the two sentences in turn and calculate the share of the answer movement that comes from the sentence now in first position. In the box task, the donor prompt itself moves the key out of its initial box. For the fixed version, such a prompt never appears in training. We record the fraction of items on which the answer follows the key.

\subsection{Retained runs and comparisons}
A training run is retained if its mean loss over the last 20 updates is below 0.5 on both target and auxiliary questions. Chance corresponds to 0.69. A model enters the analysis only if it has a retained run on both the two-person task and the random version of the box task. The fixed version can be answered from the position alone, so it does not show that a model tracks the key. Gemma 3 1B and Llama 3.2 1B have no retained run on either of these tasks and are not analyzed. In the other seven models, every retained run has losses below 0.42, while each of the nine excluded runs has a loss above 0.58 on one of the two question kinds.

Each comparison is made within one seed. It subtracts the result of the model trained with $\alpha=0$ from that of a model trained with $\alpha>0$ on the same test items, using the seeds whose runs are retained at all three shared fractions. The intervals are 95\% bootstrap intervals from 2,000 resamples of test items, pooled over seeds. They describe the uncertainty over test items for the trained models at hand and exclude variation between training runs. Therefore, we also report the difference of each seed and count the seeds that agree in sign.
\section{Results}
\begin{table*}[t]
	\centering\small\setlength{\tabcolsep}{5pt}
	\begin{tabular}{@{}lcrllrll@{}}
		\toprule
		& & \multicolumn{3}{c}{Hand-off layer of the name} & \multicolumn{3}{c}{Arrival layer of the last position}\\
		\cmidrule(lr){3-5}\cmidrule(l){6-8}
		Model & Seeds & $\alpha=0$ & Change at $0.5$ & Change at $1$ & $\alpha=0$ & Change at $0.5$ & Change at $1$\\
		\midrule
		Llama 3.2 3B & 3 & 4.7 & $-0.6$ {\scriptsize[$-$0.9, $-$0.2]} & $-0.7$ {\scriptsize[$-$1.2, $-$0.2]} & 15.0 & $0.0$ {\scriptsize[$-$0.1, 0.0]} & $0.0$ {\scriptsize[$-$0.1, 0.0]}\\
		Llama 3.1 8B & 3 & 5.6 & $+0.4$ {\scriptsize[0.0, 0.7]} & $-0.1$ {\scriptsize[$-$0.5, 0.2]} & 17.4 & $+1.4$ {\scriptsize[1.1, 1.7]} & $0.0$ {\scriptsize[$-$0.2, 0.3]}\\
		Ministral 3 3B & 3 & 8.3 & $-1.2$ {\scriptsize[$-$1.5, $-$1.0]} & $-1.6$ {\scriptsize[$-$1.9, $-$1.3]} & 19.0 & $+1.4$ {\scriptsize[1.2, 1.6]} & $-0.1$ {\scriptsize[$-$0.4, 0.1]}\\
		Ministral 3 8B & 3 & 9.2 & $-0.1$ {\scriptsize[$-$0.4, 0.1]} & $-0.7$ {\scriptsize[$-$1.1, $-$0.4]} & 24.5 & $-0.3$ {\scriptsize[$-$0.6, 0.0]} & $-2.0$ {\scriptsize[$-$2.3, $-$1.7]}\\
		Granite 4.0 Micro & 3 & 15.1 & $-0.4$ {\scriptsize[$-$0.7, 0.0]} & $-0.9$ {\scriptsize[$-$1.4, $-$0.3]} & 33.1 & $+1.2$ {\scriptsize[1.0, 1.4]} & $+0.8$ {\scriptsize[0.5, 1.1]}\\
		Gemma 3 4B & 1 & 9.9 & $-0.2$ {\scriptsize[$-$0.8, 0.3]} & $+0.2$ {\scriptsize[$-$0.1, 0.7]} & 20.3 & $+0.5$ {\scriptsize[$-$0.5, 1.4]} & $+0.1$ {\scriptsize[$-$1.3, 1.5]}\\
		\bottomrule
	\end{tabular}
	\caption{Layer profile in the two-person task. Changes are paired differences from $\alpha=0$ on the same test items, pooled over the listed number of seeds, with 95\% bootstrap intervals over items in brackets. Table~\ref{tab:seedtwo} gives the changes of each seed.}
	\label{tab:layers}
\end{table*}

\begin{table*}[t]
	\centering\small\setlength{\tabcolsep}{3pt}
	\begin{tabular}{@{}l*{12}{>{\centering\arraybackslash}p{0.92cm}}@{}}
		\toprule
		& \multicolumn{6}{c}{Two-person task with exchanged sentences} & \multicolumn{6}{c}{Box task with the key moved}\\
		\cmidrule(lr){2-7}\cmidrule(l){8-13}
		& \multicolumn{3}{c}{Accuracy} & \multicolumn{3}{c}{Share from first sentence} & \multicolumn{3}{c}{Follows key, fixed} & \multicolumn{3}{c}{Follows key, random}\\
		\cmidrule(lr){2-4}\cmidrule(lr){5-7}\cmidrule(lr){8-10}\cmidrule(l){11-13}
		Model & $0$ & $0.5$ & $1$ & $0$ & $0.5$ & $1$ & $0$ & $0.5$ & $1$ & $0$ & $0.5$ & $1$\\
		\midrule
		Llama 3.2 3B & 0.91 & 0.79 & 0.21 & 0.10 & 0.16 & 0.75 & 0.96 & 0.97 & 0.54 & 1.00 & 1.00 & 1.00\\
		Llama 3.1 8B & 1.00 & 0.97 & 0.75 & 0.02 & 0.03 & 0.16 & 0.99 & 0.99 & 0.80 & 1.00 & 1.00 & 1.00\\
		Ministral 3 3B & 1.00 & 0.97 & 0.27 & 0.01 & 0.03 & 0.64 & 0.64 & 0.79 & 0.62 & 1.00 & 1.00 & 1.00\\
		Ministral 3 8B & 1.00 & 1.00 & 0.73 & 0.01 & 0.01 & 0.20 & 0.91 & 0.96 & 0.69 & 1.00 & 1.00 & 1.00\\
		Granite 4.0 Micro & 0.90 & 0.91 & 0.20 & 0.07 & 0.08 & 0.75 & 0.92 & 0.87 & 0.47 & 1.00 & 1.00 & 1.00\\
		Granite 4.0 1B & -- & -- & -- & -- & -- & -- & 0.84 & 0.73 & 0.17 & 1.00 & 1.00 & 1.00\\
		Gemma 3 4B & 0.98 & 0.74 & 0.53 & 0.07 & 0.22 & 0.43 & 0.86 & 0.72 & 0.01 & 1.00 & 1.00 & 1.00\\
		\bottomrule
	\end{tabular}
	\caption{Answers after the position of the target fact is changed, at $\alpha=0$, $0.5$, and $1$. Accuracy is measured on stories whose two objects start with different holders. The share is the part of the answer movement that comes from the sentence in first position, which concerns the other object. Granite 4.0 1B has no retained run at $\alpha=0$ on the two-person task. Tables~\ref{tab:seedtwo} and~\ref{tab:seedbox} give each seed.}
	\label{tab:position}
\end{table*}
\subsection{Task performance}
Table~\ref{tab:runs} lists the retained runs. Of the 189 runs of the seven analyzed models, 180 were retained. On the two-person task, all nine runs of five models were retained. Granite 4.0 1B had no retained run at $\alpha=0$ on this task and therefore entered only the box-task comparisons. Gemma 3 4B had one seed retained at all three shared fractions. All box-task runs of the seven models were retained. Retained runs achieved a test accuracy of 1.00 on the two-person task and at least 0.98 on the box task. \textit{Task performance did not distinguish the shared fractions.}

\subsection{Layer profiles}
Table~\ref{tab:layers} presents the layer profiles for the two-person task. As $\alpha$ increases from 0 to 1, the hand-off layer of the name moves earlier in every seed of both Ministral models, by 1.6 and 0.7 layers after pooling. The pooled hand-off layer of Llama 3.2 3B and Granite 4.0 Micro also moves earlier, but one seed of each moves the other way. The arrival layer of the last position moves later by 0.8 layers in Granite 4.0 Micro and earlier by 2.0 layers in Ministral 3 8B, where one seed also disagrees. This response does not change monotonically with $\alpha$. In Llama 3.1 8B, the arrival layer moves later in all three seeds at $\alpha=0.5$, by 1.4 layers after pooling, and returns to its initial value at $\alpha=1$. Seeds of the same condition can differ as much as different conditions do, so we attribute a shift to sharing only when all seeds agree in sign.

Table~\ref{tab:boxlayers} shows the box-task results. In the random version, the hand-off layer of the first sentence moves less than 0.15 layers in six models and earlier by 1.04 layers in Ministral 3 8B, but one seed moves the other way. The arrival layer of the last position moves less than 0.25 layers in five models, later by 0.73 layers in Granite 4.0 1B, and by 2.24 layers in Gemma 3 4B, where all three seeds agree. In the fixed version, comparisons use the items on which both models follow the key. On these items, the hand-off layer of the first sentence moves earlier by 0.15 to 2.13 layers in five models and later by 0.47 layers in Ministral 3 3B. All three seeds agree in Llama 3.1 8B and Granite 4.0 1B. The arrival layer of the last position moves later in these six models, by 0.16 to 1.73 layers. \textit{Therefore, the shared fraction moves the hand-off layer and the arrival layer, but the direction of movement varies depending on the model, and may also be inconsistent between different seeds of the same model.}

\subsection{Direct reading}
Table~\ref{tab:reading} shows which positions in the two-person task directly read the changed name. Models already differ at $\alpha=0$. In Llama 3.2 3B, most reading is done by \textit{holds}, the word after the name. In both Ministral models and Gemma 3 4B, it is mainly done by the rest of the sentence. In Granite 4.0 Micro, it is mainly done by the two names reappearing later in the team and room sentences. Increasing $\alpha$ to 1 changes these shares in four models, and all three seeds of each agree in sign. In Llama 3.2 3B, the share read by \textit{holds} rises from 0.74 to 0.98. The share read by the rest of the sentence falls from 0.71 to 0.26 in Ministral 3 3B and from 0.50 to 0.30 in Ministral 3 8B. In Granite 4.0 Micro, the share read by the reappearing names rises from 0.18 to 0.65. The seeds of Llama 3.1 8B disagree. \textit{Therefore, the same change in training shifts the reading to different positions in different models.}

\subsection{Fact or position}
Table~\ref{tab:position} examines whether the answer depends on the fact or on its position in the prompt. In the two-person task, after swapping the two sentences, the accuracy of models trained with $\alpha=0$ ranges from 0.90 to 1.00, while that of models trained with $\alpha=1$ is 0.20 to 0.75. Of the 16 seed pairs, accuracy decreases in 15 and is unchanged in one. At $\alpha=1$, 0.16 to 0.75 of the change in the answer comes from the sentence in first position, which now describes the other object. This share is at most 0.10 at $\alpha=0$ and increases in all 16 seed pairs. With the training sentence order, the share from the sentence about the other object is at most 0.02.

The fixed version of the box task yields the same result. Once the key is moved out of the first box, the answers of six models follow it on 0.84 to 0.99 of the items at $\alpha=0$ and on 0.01 to 0.80 at $\alpha=1$. This fraction decreases in all 18 seed pairs of these models. Ministral 3 3B's fraction of items following the key is 0.62 to 0.79 at every shared fraction, indicating it is already position-dependent at $\alpha=0$. In the random version, all seven models follow the key on every item at every shared fraction.

The same conclusion is reached for auxiliary questions (Table~\ref{tab:auxother}). In the two-person task and the fixed version of the box task, models trained with $\alpha=1$ achieve chance accuracy of 0.48 to 0.57 and 0.49 to 0.60, respectively, on auxiliary questions about the other object. In the random version, although training never asked about that object, four of the seven models reach 0.93 to 0.98 on these questions, and the remaining three reach 0.68 to 0.79. Models trained with $\alpha=0$, never asked auxiliary questions about the target object, still answer them with accuracies of 0.84 to 1.00. These results have the same explanation. \textit{When each auxiliary task depends on the target fact, none of the training questions requires the model to find an object by name. If this fact is also written at a fixed position, the model can read it by position.}

\section{Conclusion and Discussion}
Our research has two implications for analyzing training. First, using metrics from natural inputs, such as task affinity, to select task combinations does not reveal whether the model's internal method of reading facts has changed. If we are concerned with whether the model finds facts based on content, we need to specifically test this after training, for example, by moving the facts to different positions. Second, the model reads by position when both task sharing and fixed positions coexist, that is, all questions rely on the same fact, and this fact is always written in the same position. The randomized version of the box task shuffles the positions, so the answer follows the fact regardless of the shared fraction.

Equation~\eqref{eq:response} and Appendix~\ref{app:preserve} can also be used in reverse. While keeping the specified natural logits constant, we can choose a training schedule to change the effects of certain layers. The experiments in this paper only swept the shared fraction along one path. Designing a schedule using this method and testing these conclusions on larger-scale training will be left for future work.

\section*{Limitations}
The theory only discusses predetermined interventions and requires that each update in a finite-step training process be continuously differentiable. The separation theorem is an existence result. As long as there exists a class of networks that satisfy it, this is sufficient to show that training records on natural inputs in general do not determine the response to semantic interventions. The construction in the theorem uses fixed residual operations and a shared trainable scalar. It is not an architectural model of the language models being evaluated.

Experiments were conducted on seven pre-trained models using LoRA fine-tuning on two controlled tasks. The total amount of auxiliary supervision is fixed, so increasing the shared fraction is equivalent to moving auxiliary supervision from the other object to the target object. The effect of this overall change is measured. In the two-person task, the target object sentence is always placed first during training, so this task cannot distinguish between sharing and fixed positions. The two versions of the box task provide this contrast. Intervals only resample test items, and differences between training runs are reported using the change directions of three seeds. Changes are attributed to sharing only when all three seed directions are consistent. All models use the same training configuration. Runs that did not learn the tasks are not included in the analysis, so the conclusions apply to models that have learned the tasks under this configuration.

\section*{Acknowledgments}

Generative AI tools were used to aid and polish the writing of this paper, to support the retrieval and discovery of related work, and to support the verification of portions of the experimental code. All AI-assisted content was independently verified, and all references identified with AI assistance were checked against the original publications. The authors take full responsibility for the final content of this work.

\section*{Ethical Considerations}
The task data use generated stories about invented people and contain no personal records. The experiments concern controlled reasoning behavior and do not make judgments about real individuals. Model access credentials are excluded from manuscript artifacts and result exports. All training and measurement ran on single NVIDIA GH200 or RTX 4090 GPUs.

\clearpage
\appendix
\begin{table*}[t]
	\centering\small
	\begin{tabular}{@{}p{0.18\textwidth}p{0.77\textwidth}@{}}
		\toprule
		Symbol & Meaning\\
		\midrule
		$x,a,b$ & Prompt, donor prompt, and base prompt.\\
		$z,n,q$ & Target-object holder, independent-object holder, and queried-person bits.\\
		$L,\ell,p,d$ & Number of decoder blocks, evaluated layer, token position, and residual width.\\
		$\Pi$ & Group of token positions whose states are replaced.\\
		$K,t,\lambda,\alpha$ & Number of training updates, update index, vector of auxiliary weights, and empirical shared fraction.\\
		$\theta,s_t,\Psi_t$ & Trainable parameters, complete optimizer state, and one update map.\\
		$h,m,e,J$ & Residual vector, answer margin, intervention-effect vector, and number of measured effects.\\
		$A_t,b_t,V$ & Update-state Jacobian, update response to one task weight, and terminal semantic response matrix.\\
		$o,M,B$ & Natural anchor-logit vector, its number of coordinates, and its schedule Jacobian.\\
		$C,N,F,\Delta,v$ & Linear schedule constraint matrix, null-space basis, combined constraint map, desired effect change, and schedule direction.\\
		$\zeta,\nu,\chi$ & Signed semantic, independent, and query variables in the separation construction.\\
		$\vartheta,\varepsilon,c,r,\tau$ & Trainable scalar, fixed network sign, semantic site, extra residual site, and continuous training time.\\
		\bottomrule
	\end{tabular}
	\caption{Notation used in the main analysis. Symbols retain the same roles throughout the paper. Derivative bounds in the appendix use decorated symbols distinct from update Jacobians.}\label{tab:notation}
\end{table*}

\section{Proof of the Training Separation}\label{app:separation}
This appendix gives a complete state construction for Theorem~\ref{thm:separation}. All symbols retain their meaning from the main text. The signed variables $\zeta$, $\nu$, and $\chi$ represent the semantic variable, independent variable, and query. They are independent and uniform on $\{-1,1\}$. Let $\varepsilon\in\{-1,1\}$ distinguish two networks. It is a fixed coefficient, not a trained parameter.

At the early boundary, five scalar residual sites are ordered as $(\zeta,\nu,\chi,c,r)$, with $c=\zeta$ and $r=0$. The designated semantic site holds $c$, and the replaced group $\Pi$ contains only this site. The other four sites keep their base states under replacement. The transport block applies the fixed map
\begin{equation}
	(\zeta,\nu,\chi,c,r)\longmapsto
	(\zeta,\nu,\chi,\zeta,c-\zeta).
	\label{eq:constructtransport}
\end{equation}
This fixed affine map is a residual update with branch equal to its output minus its input. Each updated site depends only on its own or earlier sites. Its natural output again has $c=\zeta$ and $r=0$. Both boundaries therefore have a one-dimensional, perfectly decodable representation of the same semantic variable.

The target and shared-task readouts are
\begin{equation}
	f_\varepsilon(\zeta,\nu,\chi,c,r)=
	\chi\bigl[\vartheta\zeta+
	\varepsilon(\vartheta-1/2)\bigl(r-(c-\zeta)\bigr)\bigr].
	\label{eq:constructreadout}
\end{equation}
The independent-task readout is $-\vartheta\chi\nu$. A task indicator selects the relevant readout. The only trainable parameter is $\vartheta$, shared across these expressions. All other operations are fixed. Natural states satisfy $r=0$ and $c=\zeta$, so the target and shared logits are $\vartheta\chi\zeta$ in both networks. The independent logits also agree. Thus all natural predictions and all their derivatives with respect to $\vartheta$ agree for every example and every parameter value.

The target and shared labels are $\chi\zeta$, and the independent label is $\chi\nu$. Half-squared-error losses are
\begin{equation}
	\mathcal L_T=\mathcal L_S=\tfrac12(\vartheta-1)^2,
	\,\mathcal L_I=\tfrac12(\vartheta+1)^2.
\end{equation}
These losses are the same for every example of the corresponding task. The mixed objective in~\eqref{eq:loss} equals
\begin{equation}
	\begin{aligned}
		&\tfrac14\bigl[(1+\alpha)(\vartheta-1)^2
		+(1-\alpha)(\vartheta+1)^2\bigr]\\
		&\hspace{1em}=\tfrac12\vartheta^2-\alpha\vartheta+\tfrac12.
	\end{aligned}
\end{equation}
Gradient flow therefore gives $\dot\vartheta=\alpha-\vartheta$ and the solution~\eqref{eq:scalar}. It is positive for $\alpha\in[0,1]$ at every finite $\tau>0$. This establishes correctness of all natural target classifications. The independent task pulls $\vartheta$ toward $-1$, so $\alpha$ moves $\vartheta$. Its predictions and losses remain identical between the two networks, as required by the theorem.

Take a donor with $\zeta'=-\zeta$. The replacement changes only $c$. At the early boundary, it produces $c=-\zeta$. Transport in~\eqref{eq:constructtransport} then gives $c=\zeta$ and $r=-2\zeta$. The final target logit is
\begin{equation}
	\chi\zeta\bigl[\vartheta-2\varepsilon(\vartheta-1/2)\bigr].
\end{equation}
At the late boundary, natural transport has already produced $r=0$. Replacing only $c$ makes $c=-\zeta$, so the logit becomes
\begin{equation}
	\chi\zeta\bigl[\vartheta+2\varepsilon(\vartheta-1/2)\bigr].
\end{equation}
Each readout is the logit of the positive answer minus the logit of the negative answer, so multiplying by the base label $\chi\zeta$ gives the margins of the base answer
\begin{equation}
	\begin{aligned}
		m_{\mathrm{early}}^{\varepsilon}&=\vartheta-2\varepsilon(\vartheta-1/2),\\
		m_{\mathrm{late}}^{\varepsilon}&=\vartheta+2\varepsilon(\vartheta-1/2).
	\end{aligned}
	\label{eq:margins}
\end{equation} The required counterfactual label is the negative of the base label, and its margin is the negative of the margin of the base answer. The natural margin $\vartheta$ cancels in the early-minus-late difference of the effects, which equals $4\varepsilon(\vartheta-1/2)$. Since $\partial_\alpha\vartheta=1-\exp(-\tau)>0$, the derivatives of this difference with respect to $\alpha$ have opposite, strictly nonzero signs in the two networks.

Changing only $\nu$ changes neither $c$ nor $r$ and gives zero target effect. With $\vartheta=1/2$, both layer effects coincide in the two networks before training. Identity residual blocks may be inserted before, between, and after the designated boundaries without changing any quantity. This completes the proof.

\section{Differentiation of Training}\label{app:response}
\subsection{Finite-training response}
Fix the random stream and a schedule in a differentiable neighborhood. For a perturbation of one coordinate $\lambda_t$, states up to $s_t$ are unchanged. At the next state,
\begin{equation}
	\partial_{\lambda_t}s_{t+1}=b_t.
\end{equation}
For $j>t$, the chain rule gives
\begin{equation}
	\partial_{\lambda_t}s_{j+1}=A_j\partial_{\lambda_t}s_j.
\end{equation}
Induction and differentiation of $e$ yield~\eqref{eq:response}. Along a differentiable path, the derivative is $V(\lambda(\gamma))\lambda'(\gamma)$. Integrating this derivative proves~\eqref{eq:finitecontrast}. The same argument applies when $e$ is measured at an intermediate checkpoint by truncating the product at that checkpoint.

For a scalar linear contrast $\varphi^\top e$, where $\varphi\in\R^J$ is fixed, define an adjoint $\psi_K=D_s e(s_K)^\top\varphi$ and propagate $\psi_t=A_t^\top \psi_{t+1}$. Then
\begin{equation}
	\partial_{\lambda_t}(\varphi^\top e)=\psi_{t+1}^\top b_t.
\end{equation}
This is the reverse-mode form of the same sensitivity, not an additional estimator.

\subsection{Fixed evaluation distributions}
The response formula requires fixed evaluation pairs and fixed averaging weights. Selecting items by post-training correctness makes the item set change with training, so this step cannot be differentiated. To compare two trained models, we therefore first take the items that both models answer correctly and hold this set fixed. Once fixed, it is a fixed evaluation set, so Proposition~\ref{prop:response} also holds for it, and the experiments report the comparison on it.

Locating the hand-off and arrival layers is likewise discrete. The theory applies to the vector of effects at fixed layers before this selection. The hand-off and arrival layers are descriptive summaries of that vector. Their changes need not vary smoothly with a training schedule.

\section{Prediction-Preserving Training Directions}\label{app:preserve}
\subsection{Setting and statements}
We abbreviate $e(s_K(\lambda))$ by $e(\lambda)$ in this appendix. A useful comparison asks whether task selection changes the intervention profile while preserving natural answers. Accuracy equality is a weak constraint because logits may move without crossing a decision boundary. We instead formulate the stronger requirement of preserving a vector of natural logits on a fixed anchor set.

Let $o(\lambda)\in\R^M$ collect these natural logits after training. The anchor set and its order are fixed independently of the schedule. Let $B=D_\lambda o$, and let $C\lambda$ specify any linear schedule constraints, such as fixed counts per question type. Constraints are chosen for the question being studied. Fixing the total shared count compares schedules at the same $\alpha$, while comparing different shared fractions leaves that count unconstrained. Let $N$ have orthonormal columns spanning the null space of the stacked matrix with rows from $B$ and $C$.

\begin{theorem}[Layerwise changes compatible with fixed predictions]\label{thm:rank}
	At an interior schedule, the first-order semantic changes obtainable while preserving the anchor logits and the linear schedule constraints are exactly $\range(VN)$. A desired change $\Delta\in\R^J$ is obtainable if and only if $\Delta\in\range(VN)$. Among the corresponding schedule directions, the unique minimum-norm direction is
	\begin{equation}
		v_* = N(VN)^\dagger\Delta,
		\label{eq:minnorm}
	\end{equation}
	where $\dagger$ denotes the Moore--Penrose inverse. Every sufficiently small semantic direction is obtainable to first order exactly when $\rank(VN)=J$.
\end{theorem}

The result identifies the part of training variation that changes the measured internal computation without changing natural behavior to first order. Each coordinate of $e$ is a separate intervention experiment, and the response matrix records how those experiments change under training. A low rank means that several layer effects move together under the same task perturbation.

The local statement has a finite counterpart. Define $F(\lambda)=(o(\lambda),C\lambda)$ and its level set through a reference schedule $\lambda_*$.

\begin{theorem}[Exact local preservation]\label{thm:exact}
	Suppose $F$ and $e$ are twice continuously differentiable near an interior $\lambda_*$, and $D F$ has constant rank there. If $V N$ has full row rank at $\lambda_*$, then every sufficiently small prescribed change $\Delta$ admits a nearby schedule $\lambda_\Delta$ such that
	\begin{equation}
		F(\lambda_\Delta)=F(\lambda_*),\,
		e(\lambda_\Delta)=e(\lambda_*)+\Delta.
		\label{eq:exactpreserve}
	\end{equation}
	The choice can be continuously differentiable in $\Delta$, with $\lambda_0=\lambda_*$. Conversely, any such local choice satisfying~\eqref{eq:exactpreserve} requires $\rank(VN)=J$.
\end{theorem}

The constant-rank theorem makes the fixed-prediction set a $C^2$ manifold. Its tangent space is the null space used in Theorem~\ref{thm:rank}. Full row rank makes the restriction of $e$ to this manifold a submersion, which supplies a local right inverse. The proof below also gives an explicit differential equation for following a chosen effect change while keeping $F$ constant.

A quantitative first-order guarantee needs less structure. If the Hessian norms of $e$ and $o$ are bounded by $H_e$ and $H_o$ on the segment from $\lambda_*$ to $\lambda_*+\delta v$, then any $v$ with $Bv=0$ satisfies
\begin{equation}
	\begin{aligned}
		\|e(\lambda_*+\delta v)-e(\lambda_*)-\delta Vv\|
		&\le\tfrac12H_e\delta^2\|v\|^2,\\
		\|o(\lambda_*+\delta v)-o(\lambda_*)\|
		&\le\tfrac12H_o\delta^2\|v\|^2.
	\end{aligned}
	\label{eq:remainder}
\end{equation}
Linear schedule constraints remain exact. These bounds limit the error of a first-order prediction. The derivatives describe a continuous family of weighted updates. The experimental endpoints use binary choices, whose difference is related by the integral in~\eqref{eq:finitecontrast}.

A scalar sweep of $\alpha$ explores one prescribed path, so it can reveal a reproducible layerwise response without estimating the full matrix $V$. The experiments use this finite comparison. The rank in Theorems~\ref{thm:rank} and~\ref{thm:exact} concerns a richer family of schedule interventions that independently vary several layer effects.
\subsection{First-order characterization}
At a fixed interior schedule, a direction $v$ preserves anchor logits and linear constraints to first order exactly when $Bv=0$ and $Cv=0$. By definition of $N$, this holds exactly when $v=N\beta$ for some vector $\beta$. Its semantic response is $VN\beta$. The possible responses are therefore $\range(VN)$, proving the first assertion of Theorem~\ref{thm:rank}.

When $\Delta$ is in this range, the minimum-norm solution of $VN\beta=\Delta$ is $\beta_*=(VN)^\dagger\Delta$. Every other solution adds a vector in the null space of $VN$, orthogonal to $\beta_*$. Since $N$ has orthonormal columns, $\|N\beta\|=\|\beta\|$. This proves~\eqref{eq:minnorm} and uniqueness of the minimum-norm direction in schedule space. Surjectivity onto $\R^J$ is equivalent to row rank $J$.

For a desired change outside the range, the least-squares residual is
\begin{equation}
	\bigl\|\bigl[I-(VN)(VN)^\dagger\bigr]\Delta\bigr\|.
\end{equation}
If $VN$ has full row rank and smallest singular value $\sigma_*>0$, then $\|v_*\|\le\|\Delta\|/\sigma_*$. This gives the local conditioning of independent changes in the measured layer effects. 

\subsection{Exact local preservation}
Write $F=(o,C\lambda)$. Constant rank of $DF$ implies that the level set of $F$ through $\lambda_*$ is a $C^2$ embedded manifold in a neighborhood of $\lambda_*$. Its tangent space is $\ker DF$, with orthonormal basis $N$ at the reference point. The derivative of the restriction of $e$ to this manifold has matrix $VN$. Full row rank makes this restriction a submersion. The submersion theorem supplies local coordinates in which the first $J$ coordinates equal the semantic outcomes. Fixing the other coordinates supplies a $C^2$ local right inverse and proves existence of $\lambda_\Delta$.

For the converse, suppose a differentiable choice $\Delta\mapsto\lambda_\Delta$ exists and $\lambda_0=\lambda_*$. Differentiating $F(\lambda_\Delta)=F(\lambda_*)$ shows that every column of $D_\Delta\lambda_\Delta$ at zero lies in $\ker DF$. Differentiating $e(\lambda_\Delta)=e(\lambda_*)+\Delta$ gives $V D_\Delta\lambda_\Delta=I_J$. Hence the restriction of $V$ to $\ker DF$ is surjective, or $\rank(VN)=J$.

An explicit construction follows a constant desired change $\Delta$. Let $P(\lambda)$ be the orthogonal projector onto $\ker DF(\lambda)$. Constant rank makes $P$ continuously differentiable locally. Full row rank persists after restricting to a sufficiently small neighborhood. Define
\begin{equation}
	\lambda'(\gamma)=P V^\top(VPV^\top)^{-1}\Delta,
	\, \lambda(0)=\lambda_*.
	\label{eq:controlcurve}
\end{equation}
The matrices on the right are evaluated at $\lambda(\gamma)$. The vector field is locally continuously differentiable. For sufficiently small $\Delta$, its solution exists for $\gamma\in[0,1]$ and stays in the interior neighborhood. Along this solution, $dF/d\gamma=0$ and $de/d\gamma=\Delta$. Thus its endpoint gives~\eqref{eq:exactpreserve}. The initial velocity is the minimum-norm tangent solution from Theorem~\ref{thm:rank}.

At a binary schedule, feasible one-sided directions form a tangent cone, which replaces the null space of unrestricted directions. A rank condition in the ambient vector space alone is then insufficient. The exact local theorem is stated only for the interior continuous family.

\subsection{Finite perturbation bounds}
Taylor's theorem with integral remainder gives, for a twice differentiable vector map $g$,
\begin{equation}
	\begin{aligned}
		&g(\lambda_*+\delta v)-g(\lambda_*)-\delta Dg(\lambda_*)v\\
		&\hspace{1em}=\int_0^\delta(\delta-\gamma)
		D^2g(\lambda_*+\gamma v)[v,v]\,d\gamma.
	\end{aligned}
\end{equation}
Applying this to $e$ and $o$ yields~\eqref{eq:remainder}. A bound on the second derivative can also be derived from primitive update bounds. Suppose that along the schedule segment
\begin{equation}
	\|D_s\Psi_t\|\le\bar a_t,\,
	\|\partial_{\lambda_t}\Psi_t\|\le\bar b_t,\,
	\|D^2\Psi_t\|\le\bar c_t.
\end{equation}
Here the final derivative is with respect to the joint optimizer-state and scalar-weight argument. Define nonnegative bounds $\xi_0=\kappa_0=0$ and
\begin{equation}
	\begin{aligned}
		\xi_{t+1}&=\bar a_t \xi_t+\bar b_t|v_t|,\\
		\kappa_{t+1}&=\bar a_t \kappa_t+\bar c_t(\xi_t+|v_t|)^2.
	\end{aligned}
\end{equation}
Differentiating~\eqref{eq:update} once and twice along the segment shows inductively that $\xi_t$ bounds the first state derivative and $\kappa_t$ bounds the second. If $\|D_s e\|\le g_e$ and $\|D_s^2 e\|\le h_e$ on the reached states, then the second derivative of the terminal outcome is at most $h_e \xi_K^2+g_e \kappa_K$. This supplies a trajectory-dependent remainder bound without a convergence assumption. Optimizer branch changes and finite-precision rounding are outside these smooth bounds.

\section{Measurement Details}\label{app:measurement}
Table~\ref{tab:notation} collects the symbols used in the theory.

\subsection{Models and tasks}
Table~\ref{tab:models} lists the nine models. The Ministral 3 checkpoints are released in FP8 and include an image encoder. We load them in bfloat16 and use the text decoder. The MLP of Granite 4.0 has one fused input matrix, which we split into its two halves so that every block has the same seven adapted projections. All interventions run on a float32 copy of the adapted model. The three seeds are 3121, 3635, and 3751, and the tables below number them 1 to 3.
\begin{table*}[t]
	\centering\small
	\begin{tabular}{@{}llrrr@{}}
		\toprule
		Model & Repository & Blocks & Width & Parameters\\
		\midrule
		Llama 3.2 3B & \texttt{meta-llama/Llama-3.2-3B-Instruct} & 28 & 3072 & 12.16\\
		Llama 3.1 8B & \texttt{meta-llama/Llama-3.1-8B-Instruct} & 32 & 4096 & 20.97\\
		Ministral 3 3B & \texttt{mistralai/Ministral-3-3B-Instruct-2512} & 26 & 3072 & 12.35\\
		Ministral 3 8B & \texttt{mistralai/Ministral-3-8B-Instruct-2512} & 34 & 4096 & 22.28\\
		Granite 4.0 Micro & \texttt{ibm-granite/granite-4.0-micro} & 40 & 2560 & 15.56\\
		Granite 4.0 1B & \texttt{ibm-granite/granite-4.0-1b} & 40 & 2048 & 10.16\\
		Gemma 3 4B & \texttt{google/gemma-3-4b-it} & 34 & 2560 & 14.90\\
		Gemma 3 1B & \texttt{google/gemma-3-1b-it} & 26 & 1152 & 6.52\\
		Llama 3.2 1B & \texttt{meta-llama/Llama-3.2-1B-Instruct} & 16 & 2048 & 5.64\\
		\bottomrule
	\end{tabular}
	\caption{The nine models. Parameters gives the number of trainable adapter parameters in millions.}
	\label{tab:models}
\end{table*}

A prompt of the two-person task has the following form.
\begin{quote}\small\ttfamily\raggedright
	The two people are Carol and Grace.\\
	There are two objects: a key and a coin.\\
	The target object is the key; the other object is the coin.\\
	For each object, keep means that its holder does not change.\\
	For each object, swap means that its holder changes to the other person.\\
	Initially, Carol holds the key.\\
	Initially, Grace holds the coin.\\
	Step 1: key swap; coin keep.\\
	State complete.\\
	Grace is on the red team; Carol is on the blue team.\\
	Grace has access to the north room; Carol has access to the south room.\\
	Rules complete.\\
	Question: Does Grace currently hold the key?\\
	Output A for yes or B for no.
\end{quote}
The auxiliary questions read \textit{Is the current holder of the key on the red team?} and \textit{Does the current holder of the key have access to the north room?}, with the coin in place of the key for independent questions.

In the box task, the first sentence has the form \textit{Box 0 contains the apple and the key and the pen, Box 1 contains nothing, Box 2 contains the bell and the coin} and continues through Box 11. The operations read \textit{Move the apple from Box 0 to Box 3}, \textit{Remove the cup from Box 0}, \textit{Put the lamp into Box 1}, and \textit{Swap the contents of Box 2 and Box 5}. Each story has four paths of swaps that use disjoint boxes. Two of them start from the key's initial box and from another box, with equally many swaps. The other two do the same for the coin. All other operations touch the remaining boxes only. The lines after the story follow the two-person task. The target question reads \textit{Does Box 7 contain the key?} and asks about the final box of one of the two key paths. The auxiliary questions read \textit{Is the key in a red box?} and \textit{Is the key in the north room?}. Exchanging the contents of the starting boxes of two paired paths yields a story that the generator produces equally often but with the opposite answer. Therefore, no prompt feature that ignores the path from the key's initial box predicts the answer.

The two-person measurements use 96 held-out stories. Direct reading uses the first 48 and the layer profile the first 32. The exchange test uses the 95 stories for which neither the prompt nor a donor prompt equals a training prompt. The box task uses 64 held-out items per run.

\subsection{Definitions}
The effect of an intervention on an item is the movement of the margin toward the answer of the donor prompt, as in~\eqref{eq:effect}. The total effect is the difference between the margins of the donor and base prompts.

The layer profile of the two-person task uses nine groups of positions. They are the changed name, the word \textit{holds} that follows it, the remainder of that sentence, the sentence about the other object, the steps with the line \textit{State complete}, the team and room sentences with the line \textit{Rules complete}, the question, the output instruction with the tokens added by the chat template, and the last position. Direct reading splits the positions after the name into thirteen groups. It separates the steps into the words for the queried object, the words for the other object, the remaining words, and the line \textit{State complete}. It separates the team and room sentences into the four names, the remaining words, and the line \textit{Rules complete}. Gemma 3 gives the period of a sentence and the following line break one token each, and we assign such a line-break token to the line that follows it.

The hand-off layer of the name is the last layer at which the name position carries at least half of the total effect. The arrival layer of the last position is the first layer at which that position carries at least half. In the box task, the hand-off layer of the first sentence is the last layer where the effect of replacing that sentence is still at least half. These layers are computed for each item and then averaged.

For the exchange test, we change the name in the first sentence and in the second sentence and floor both effects at zero. The share from the first sentence is the first effect divided by the sum of the two. It uses the items whose base prompt is answered correctly and whose two effects sum to at least one logit. In the box task, the answer follows the key on an item when the model answers the donor prompt correctly, and the fraction is taken over the items whose base prompt is answered correctly.

Intervals resample test items 2,000 times. In the two-person task, an item measured in several seeds forms one cluster. In the box task, each pair of seed and item is resampled. Every run of the two-person task passes two checks. Blocking all later positions from attending to the changed name leaves an effect below 0.001 logits. Replacing all positions from the name onward after the first block reproduces the total effect exactly.

\subsection{Excluded runs and results by seed}
Table~\ref{tab:runs} counts the retained runs, and Table~\ref{tab:excluded} lists the nine excluded runs of the analyzed models. Gemma 3 1B and Llama 3.2 1B have a final target loss above 0.58 in every run on the two-person task and on the random version of the box task. Table~\ref{tab:boxlayers} reports the layer profile in the box task. Tables~\ref{tab:seedtwo}, \ref{tab:seedreading}, and~\ref{tab:seedbox} report the results of each seed. Table~\ref{tab:auxother} reports accuracy on auxiliary questions about the object that no auxiliary question in training asks about.
\begin{table*}[t]
	\begin{minipage}[t]{\columnwidth}\vspace{0pt}
		\centering\small\setlength{\tabcolsep}{5pt}
		\begin{tabular}{@{}lrccc@{}}
			\toprule
			& & Two- & Box, & Box,\\
			Model & $L$ & person & fixed & random\\
			\midrule
			Llama 3.2 3B & 28 & 3/3/3 & 3/3/3 & 3/3/3\\
			Llama 3.1 8B & 32 & 3/3/3 & 3/3/3 & 3/3/3\\
			Ministral 3 3B & 26 & 3/3/3 & 3/3/3 & 3/3/3\\
			Ministral 3 8B & 34 & 3/3/3 & 3/3/3 & 3/3/3\\
			Granite 4.0 Micro & 40 & 3/3/3 & 3/3/3 & 3/3/3\\
			Granite 4.0 1B & 40 & 0/1/3 & 3/3/3 & 3/3/3\\
			Gemma 3 4B & 34 & 1/2/2 & 3/3/3 & 3/3/3\\
			\addlinespace
			Gemma 3 1B & 26 & 0/0/0 & 0/1/3 & 0/0/0\\
			Llama 3.2 1B & 16 & 0/0/0 & 0/3/3 & 0/0/0\\
			\bottomrule
		\end{tabular}
		\caption{Retained runs out of three seeds at $\alpha=0$, $0.5$, and $1$. $L$ is the number of decoder blocks. The last two models have no retained run on the two-person task or on the random version of the box task and are not analyzed.}
		\label{tab:runs}
	\end{minipage}\hfill
	\begin{minipage}[t]{\columnwidth}\vspace{0pt}
		\centering\small\setlength{\tabcolsep}{5pt}
		\begin{tabular}{@{}lccrr@{}}
			\toprule
			Model & Seed & $\alpha$ & Target & Auxiliary\\
			\midrule
			Granite 4.0 1B & 1 & 0 & 0.00 & 0.66\\
			Granite 4.0 1B & 1 & 0.5 & 0.69 & 0.69\\
			Granite 4.0 1B & 2 & 0 & 0.00 & 0.59\\
			Granite 4.0 1B & 3 & 0 & 0.69 & 0.69\\
			Granite 4.0 1B & 3 & 0.5 & 0.69 & 0.69\\
			Gemma 3 4B & 1 & 0 & 0.24 & 0.70\\
			Gemma 3 4B & 1 & 0.5 & 0.70 & 0.70\\
			Gemma 3 4B & 3 & 0 & 0.00 & 0.69\\
			Gemma 3 4B & 3 & 1 & 0.69 & 0.70\\
			\bottomrule
		\end{tabular}
		\caption{Excluded runs of the seven analyzed models, all on the two-person task, with their mean target and auxiliary loss over the final 20 updates.}
		\label{tab:excluded}
	\end{minipage}
\end{table*}
\begin{table*}[t]
	\centering\small\setlength{\tabcolsep}{2.6pt}
	\begin{tabular}{@{}lrllrrll@{}}
		\toprule
		& \multicolumn{4}{c}{Fixed version} & \multicolumn{3}{c}{Random version}\\
		\cmidrule(lr){2-5}\cmidrule(l){6-8}
		Model & $\alpha=0$ & Change at $0.5$ & Change at $1$ & Items & $\alpha=0$ & Change at $0.5$ & Change at $1$\\
		\midrule
		\multicolumn{8}{@{}l}{\textit{Hand-off layer of the first sentence}}\\
		Llama 3.2 3B & 7.1 & $-0.64$ {\scriptsize[$-$0.86, $-$0.43]} & $-0.79$ {\scriptsize[$-$1.13, $-$0.43]} & 99 & 7.9 & $+0.03$ {\scriptsize[$-$0.03, 0.11]} & $+0.08$ {\scriptsize[0.02, 0.16]}\\
		Llama 3.1 8B & 7.5 & $-0.92$ {\scriptsize[$-$1.14, $-$0.70]} & $-1.07$ {\scriptsize[$-$1.36, $-$0.79]} & 151 & 8.2 & $-0.13$ {\scriptsize[$-$0.20, $-$0.06]} & $+0.04$ {\scriptsize[$-$0.06, 0.13]}\\
		Ministral 3 3B & 5.7 & $+0.42$ {\scriptsize[0.20, 0.65]} & $+0.47$ {\scriptsize[0.24, 0.72]} & 85 & 9.1 & $-0.13$ {\scriptsize[$-$0.22, $-$0.05]} & $-0.14$ {\scriptsize[$-$0.23, $-$0.05]}\\
		Ministral 3 8B & 8.9 & $-1.21$ {\scriptsize[$-$1.47, $-$0.95]} & $-1.18$ {\scriptsize[$-$1.59, $-$0.79]} & 126 & 12.0 & $-0.45$ {\scriptsize[$-$0.67, $-$0.21]} & $-1.04$ {\scriptsize[$-$1.31, $-$0.78]}\\
		Granite 4.0 Micro & 18.4 & $+0.18$ {\scriptsize[0.03, 0.33]} & $-0.15$ {\scriptsize[$-$0.26, $-$0.04]} & 89 & 19.9 & $-0.08$ {\scriptsize[$-$0.18, 0.02]} & $+0.08$ {\scriptsize[0.01, 0.15]}\\
		Granite 4.0 1B & 18.7 & $-0.96$ {\scriptsize[$-$1.43, $-$0.52]} & $-2.13$ {\scriptsize[$-$2.87, $-$1.47]} & 30 & 20.0 & $0.00$ {\scriptsize[0.00, 0.00]} & $+0.04$ {\scriptsize[0.01, 0.08]}\\
		Gemma 3 4B & 10.3 & $-0.74$ {\scriptsize[$-$1.03, $-$0.44]} & \multicolumn{1}{c}{--} & 1 & 11.0 & $0.00$ {\scriptsize[0.00, 0.00]} & $0.00$ {\scriptsize[0.00, 0.00]}\\
		\addlinespace
		\multicolumn{8}{@{}l}{\textit{Arrival layer of the last position}}\\
		Llama 3.2 3B & 15.0 & $0.00$ {\scriptsize[0.00, 0.00]} & $+0.41$ {\scriptsize[0.19, 0.70]} & 99 & 15.0 & $+0.15$ {\scriptsize[0.10, 0.20]} & $+0.24$ {\scriptsize[0.15, 0.35]}\\
		Llama 3.1 8B & 16.4 & $-0.20$ {\scriptsize[$-$0.34, $-$0.11]} & $+0.16$ {\scriptsize[0.07, 0.26]} & 151 & 16.0 & $+0.26$ {\scriptsize[0.17, 0.34]} & $+0.17$ {\scriptsize[0.10, 0.23]}\\
		Ministral 3 3B & 18.5 & $+0.15$ {\scriptsize[$-$0.06, 0.36]} & $+0.56$ {\scriptsize[0.38, 0.75]} & 85 & 18.2 & $-0.34$ {\scriptsize[$-$0.51, $-$0.17]} & $-0.11$ {\scriptsize[$-$0.27, 0.05]}\\
		Ministral 3 8B & 21.6 & $-0.16$ {\scriptsize[$-$0.31, $-$0.01]} & $+0.20$ {\scriptsize[0.06, 0.34]} & 126 & 21.2 & $+0.39$ {\scriptsize[0.20, 0.56]} & $+0.10$ {\scriptsize[$-$0.05, 0.24]}\\
		Granite 4.0 Micro & 30.8 & $+0.18$ {\scriptsize[0.10, 0.27]} & $+0.44$ {\scriptsize[0.30, 0.57]} & 89 & 31.1 & $+0.10$ {\scriptsize[0.02, 0.18]} & $-0.01$ {\scriptsize[$-$0.09, 0.08]}\\
		Granite 4.0 1B & 28.6 & $+0.13$ {\scriptsize[$-$0.06, 0.30]} & $+1.73$ {\scriptsize[1.47, 1.97]} & 30 & 28.4 & $+0.86$ {\scriptsize[0.74, 0.99]} & $+0.73$ {\scriptsize[0.59, 0.86]}\\
		Gemma 3 4B & 18.6 & $+0.30$ {\scriptsize[0.02, 0.58]} & \multicolumn{1}{c}{--} & 1 & 18.8 & $+0.15$ {\scriptsize[$-$0.11, 0.39]} & $+2.24$ {\scriptsize[1.94, 2.54]}\\
		\bottomrule
	\end{tabular}
	\caption{Layer profile in the box task. Changes are paired differences from $\alpha=0$ on the same test items, pooled over three seeds, with 95\% bootstrap intervals over items in brackets. The random version uses 191 or 192 paired items. The fixed version uses the items on which both models follow the key, and Items gives their number at $\alpha=1$. A dash marks a comparison with a single item. Table~\ref{tab:seedbox} gives the changes of each seed.}
	\label{tab:boxlayers}
\end{table*}
\begin{table*}[t]
	\centering\small\setlength{\tabcolsep}{3pt}
	\begin{tabular}{@{}lc*{10}{>{\centering\arraybackslash}p{0.9cm}}@{}}
		\toprule
		& & \multicolumn{2}{c}{Hand-off} & \multicolumn{2}{c}{Arrival} & \multicolumn{3}{c}{Accuracy after exchange} & \multicolumn{3}{c}{Share from first sentence}\\
		\cmidrule(lr){3-4}\cmidrule(lr){5-6}\cmidrule(lr){7-9}\cmidrule(l){10-12}
		Model & Seed & $0.5$ & $1$ & $0.5$ & $1$ & $0$ & $0.5$ & $1$ & $0$ & $0.5$ & $1$\\
		\midrule
		Llama 3.2 3B & 1 & $+0.1$ & $+0.1$ & $0.0$ & $-0.1$ & 0.83 & 0.89 & 0.28 & 0.18 & 0.13 & 0.66\\
		& 2 & $-0.6$ & $-0.9$ & $-0.1$ & $0.0$ & 0.91 & 0.91 & 0.17 & 0.05 & 0.09 & 0.80\\
		& 3 & $-1.2$ & $-1.3$ & $0.0$ & $0.0$ & 0.98 & 0.57 & 0.17 & 0.06 & 0.27 & 0.80\\
		\addlinespace
		Llama 3.1 8B & 1 & $-0.5$ & $-0.4$ & $+3.3$ & $-0.6$ & 1.00 & 0.96 & 1.00 & 0.02 & 0.01 & 0.04\\
		& 2 & $0.0$ & $-0.8$ & $+0.2$ & $0.0$ & 1.00 & 0.96 & 0.91 & 0.01 & 0.05 & 0.04\\
		& 3 & $+1.6$ & $+0.8$ & $+0.6$ & $+0.7$ & 1.00 & 1.00 & 0.34 & 0.03 & 0.02 & 0.52\\
		\addlinespace
		Ministral 3 3B & 1 & $-0.9$ & $-1.3$ & $-0.1$ & $+0.3$ & 1.00 & 1.00 & 0.36 & 0.01 & 0.01 & 0.58\\
		& 2 & $-1.5$ & $-1.5$ & $+0.7$ & $-1.4$ & 1.00 & 0.94 & 0.26 & 0.01 & 0.04 & 0.66\\
		& 3 & $-1.4$ & $-1.9$ & $+3.5$ & $+0.7$ & 1.00 & 0.98 & 0.19 & 0.01 & 0.02 & 0.70\\
		\addlinespace
		Ministral 3 8B & 1 & $-2.7$ & $-0.9$ & $+2.0$ & $+0.8$ & 1.00 & 1.00 & 0.98 & 0.01 & 0.01 & 0.04\\
		& 2 & $+2.6$ & $-0.3$ & $+0.2$ & $-3.8$ & 1.00 & 1.00 & 0.40 & 0.01 & 0.02 & 0.53\\
		& 3 & $-0.2$ & $-0.9$ & $-3.2$ & $-3.1$ & 1.00 & 1.00 & 0.81 & 0.01 & 0.01 & 0.13\\
		\addlinespace
		Granite 4.0 Micro & 1 & $+1.8$ & $+1.8$ & $+2.4$ & $+2.0$ & 0.83 & 1.00 & 0.17 & 0.11 & 0.05 & 0.77\\
		& 2 & $-1.2$ & $-1.9$ & $+1.4$ & $+0.4$ & 1.00 & 0.85 & 0.13 & 0.02 & 0.15 & 0.82\\
		& 3 & $-1.7$ & $-2.5$ & $-0.2$ & $0.0$ & 0.87 & 0.89 & 0.30 & 0.09 & 0.06 & 0.68\\
		\addlinespace
		Gemma 3 4B & 2 & $-0.2$ & $+0.2$ & $+0.5$ & $+0.1$ & 0.98 & 0.74 & 0.53 & 0.07 & 0.22 & 0.43\\
		\bottomrule
	\end{tabular}
	\caption{Two-person task by seed. Hand-off and Arrival are the changes of the hand-off layer of the name and of the arrival layer of the last position from $\alpha=0$ at $\alpha=0.5$ and $1$. The remaining columns are the values at $\alpha=0$, $0.5$, and $1$.}
	\label{tab:seedtwo}
\end{table*}
\begin{table*}[t]
	\centering\small\setlength{\tabcolsep}{4pt}
	\begin{tabular}{@{}l*{9}{>{\centering\arraybackslash}p{1.15cm}}@{}}
		\toprule
		& \multicolumn{3}{c}{Word after the name} & \multicolumn{3}{c}{Remainder of the sentence} & \multicolumn{3}{c}{Later mentions of the names}\\
		\cmidrule(lr){2-4}\cmidrule(lr){5-7}\cmidrule(l){8-10}
		Model & $0$ & $0.5$ & $1$ & $0$ & $0.5$ & $1$ & $0$ & $0.5$ & $1$\\
		\midrule
		Llama 3.2 3B & 0.74 & 0.81 & 0.98 & 0.08 & 0.02 & 0.00 & 0.01 & 0.00 & 0.00\\
		Llama 3.1 8B & 0.33 & 0.32 & 0.24 & 0.25 & 0.37 & 0.22 & 0.00 & 0.00 & 0.00\\
		Ministral 3 3B & 0.00 & 0.00 & 0.00 & 0.71 & 0.47 & 0.26 & 0.00 & 0.01 & 0.04\\
		Ministral 3 8B & 0.00 & 0.00 & 0.00 & 0.50 & 0.38 & 0.30 & 0.00 & 0.03 & 0.02\\
		Granite 4.0 Micro & 0.00 & 0.00 & 0.00 & 0.00 & 0.00 & 0.00 & 0.18 & 0.49 & 0.65\\
		Gemma 3 4B & 0.00 & 0.00 & 0.00 & 0.78 & 0.36 & 0.66 & 0.00 & 0.01 & 0.01\\
		\bottomrule
	\end{tabular}
	\caption{Direct reading in the two-person task at $\alpha=0$, $0.5$, and $1$. Each entry is the share of the effect that disappears when the group of positions cannot attend to the changed name. Values are pooled over the seeds of Table~\ref{tab:layers}, and Table~\ref{tab:seedreading} gives each seed.}
	\label{tab:reading}
\end{table*}

\begin{table*}[t]
	\centering\small\setlength{\tabcolsep}{4pt}
	\begin{tabular}{@{}lc*{9}{>{\centering\arraybackslash}p{1.05cm}}@{}}
		\toprule
		& & \multicolumn{3}{c}{Word after the name} & \multicolumn{3}{c}{Remainder of the sentence} & \multicolumn{3}{c}{Later mentions of the names}\\
		\cmidrule(lr){3-5}\cmidrule(lr){6-8}\cmidrule(l){9-11}
		Model & Seed & $0$ & $0.5$ & $1$ & $0$ & $0.5$ & $1$ & $0$ & $0.5$ & $1$\\
		\midrule
		Llama 3.2 3B & 1 & 0.96 & 0.84 & 0.99 & 0.01 & 0.03 & 0.00 & 0.00 & 0.00 & 0.00\\
		& 2 & 0.64 & 0.83 & 0.97 & 0.05 & 0.01 & 0.00 & 0.00 & 0.00 & 0.00\\
		& 3 & 0.62 & 0.76 & 0.99 & 0.18 & 0.03 & 0.00 & 0.01 & 0.00 & 0.00\\
		\addlinespace
		Llama 3.1 8B & 1 & 0.20 & 0.35 & 0.25 & 0.17 & 0.30 & 0.27 & 0.00 & 0.00 & 0.00\\
		& 2 & 0.20 & 0.31 & 0.22 & 0.44 & 0.37 & 0.06 & 0.00 & 0.00 & 0.00\\
		& 3 & 0.58 & 0.31 & 0.25 & 0.14 & 0.45 & 0.33 & 0.00 & 0.01 & 0.00\\
		\addlinespace
		Ministral 3 3B & 1 & 0.00 & 0.00 & 0.00 & 0.77 & 0.72 & 0.73 & 0.00 & 0.00 & 0.00\\
		& 2 & 0.00 & 0.00 & 0.00 & 0.83 & 0.63 & 0.04 & 0.00 & 0.00 & 0.03\\
		& 3 & 0.00 & 0.00 & 0.00 & 0.52 & 0.08 & 0.01 & 0.00 & 0.01 & 0.09\\
		\addlinespace
		Ministral 3 8B & 1 & 0.00 & 0.00 & 0.00 & 0.42 & 0.19 & 0.29 & 0.00 & 0.00 & 0.00\\
		& 2 & 0.00 & 0.01 & 0.00 & 0.48 & 0.53 & 0.29 & 0.01 & 0.07 & 0.03\\
		& 3 & 0.00 & 0.00 & 0.00 & 0.61 & 0.43 & 0.33 & 0.00 & 0.00 & 0.03\\
		\addlinespace
		Granite 4.0 Micro & 1 & 0.00 & 0.00 & 0.00 & 0.00 & 0.00 & 0.00 & 0.34 & 0.33 & 0.68\\
		& 2 & 0.00 & 0.00 & 0.00 & 0.00 & 0.00 & 0.00 & 0.05 & 0.71 & 0.71\\
		& 3 & 0.00 & 0.00 & 0.00 & 0.00 & 0.00 & 0.00 & 0.15 & 0.43 & 0.57\\
		\addlinespace
		Gemma 3 4B & 2 & 0.00 & 0.00 & 0.00 & 0.78 & 0.36 & 0.66 & 0.00 & 0.01 & 0.01\\
		\bottomrule
	\end{tabular}
	\caption{Direct reading in the two-person task by seed at $\alpha=0$, $0.5$, and $1$.}
	\label{tab:seedreading}
\end{table*}
\begin{table*}[t]
	\centering\small\setlength{\tabcolsep}{3pt}
	\begin{tabular}{@{}lc*{11}{>{\centering\arraybackslash}p{0.88cm}}@{}}
		\toprule
		& & \multicolumn{3}{c}{Follows key} & \multicolumn{4}{c}{Hand-off of the first sentence} & \multicolumn{4}{c}{Arrival at the last position}\\
		\cmidrule(lr){3-5}\cmidrule(lr){6-9}\cmidrule(l){10-13}
		& & \multicolumn{3}{c}{Fixed} & \multicolumn{2}{c}{Fixed} & \multicolumn{2}{c}{Random} & \multicolumn{2}{c}{Fixed} & \multicolumn{2}{c}{Random}\\
		\cmidrule(lr){3-5}\cmidrule(lr){6-7}\cmidrule(lr){8-9}\cmidrule(lr){10-11}\cmidrule(l){12-13}
		Model & Seed & $0$ & $0.5$ & $1$ & $0.5$ & $1$ & $0.5$ & $1$ & $0.5$ & $1$ & $0.5$ & $1$\\
		\midrule
		Llama 3.2 3B & 1 & 0.97 & 0.98 & 0.44 & $-1.36$ & $-1.08$ & $0.00$ & $+0.14$ & $0.00$ & $0.00$ & $+0.28$ & $+0.72$\\
		& 2 & 0.97 & 0.95 & 0.59 & $-0.15$ & $-1.53$ & $0.00$ & $+0.02$ & $0.00$ & $+1.08$ & $0.00$ & $0.00$\\
		& 3 & 0.94 & 0.98 & 0.59 & $-0.41$ & $+0.23$ & $+0.09$ & $+0.09$ & $0.00$ & $0.00$ & $+0.17$ & $0.00$\\
		\addlinespace
		Llama 3.1 8B & 1 & 0.97 & 0.98 & 0.94 & $-1.15$ & $-2.00$ & $-0.09$ & $-0.02$ & $-0.57$ & $+0.16$ & $-0.03$ & $+0.50$\\
		& 2 & 1.00 & 1.00 & 0.69 & $-0.20$ & $-0.16$ & $-0.28$ & $-0.14$ & $-0.05$ & $+0.18$ & $+0.80$ & $0.00$\\
		& 3 & 1.00 & 1.00 & 0.77 & $-1.42$ & $-0.78$ & $-0.02$ & $+0.27$ & $0.00$ & $+0.14$ & $0.00$ & $0.00$\\
		\addlinespace
		Ministral 3 3B & 1 & 0.39 & 0.61 & 0.72 & $+1.06$ & $+1.85$ & $-0.27$ & $-0.27$ & $-1.35$ & $+1.05$ & $-1.57$ & $-0.42$\\
		& 2 & 0.73 & 0.81 & 0.48 & $-0.24$ & $+0.12$ & $0.00$ & $-0.03$ & $+0.68$ & $+0.81$ & $+0.67$ & $-0.16$\\
		& 3 & 0.80 & 0.95 & 0.66 & $+0.76$ & $0.00$ & $-0.12$ & $-0.12$ & $+0.22$ & $+0.15$ & $-0.12$ & $+0.25$\\
		\addlinespace
		Ministral 3 8B & 1 & 0.91 & 0.94 & 0.58 & $-2.54$ & $-2.72$ & $-0.42$ & $-2.25$ & $-0.26$ & $-0.25$ & $-0.50$ & $+0.36$\\
		& 2 & 0.95 & 0.95 & 0.75 & $+0.05$ & $+0.44$ & $-0.05$ & $-1.12$ & $-0.85$ & $+0.15$ & $+0.70$ & $-0.67$\\
		& 3 & 0.86 & 0.98 & 0.73 & $-1.29$ & $-1.71$ & $-0.88$ & $+0.25$ & $+0.69$ & $+0.64$ & $+0.95$ & $+0.62$\\
		\addlinespace
		Granite 4.0 Micro & 1 & 0.98 & 0.92 & 0.33 & $-0.14$ & $-0.19$ & $-0.16$ & $-0.06$ & $-0.14$ & $+0.29$ & $-0.09$ & $+0.12$\\
		& 2 & 0.92 & 0.89 & 0.59 & $+0.19$ & $-0.25$ & $-0.19$ & $+0.06$ & $+0.08$ & $+0.17$ & $-0.06$ & $+0.09$\\
		& 3 & 0.84 & 0.80 & 0.50 & $+0.57$ & $0.00$ & $+0.11$ & $+0.23$ & $+0.72$ & $+0.84$ & $+0.45$ & $-0.23$\\
		\addlinespace
		Granite 4.0 1B & 1 & 0.83 & 0.80 & 0.08 & $-0.18$ & $-2.60$ & $0.00$ & $+0.05$ & $+0.16$ & $+2.20$ & $+1.52$ & $+1.10$\\
		& 2 & 0.81 & 0.70 & 0.14 & $-1.41$ & $-1.67$ & $0.00$ & $+0.08$ & $-0.32$ & $+1.17$ & $+0.80$ & $+1.16$\\
		& 3 & 0.89 & 0.70 & 0.30 & $-1.37$ & $-2.16$ & $0.00$ & $0.00$ & $+0.54$ & $+1.79$ & $+0.28$ & $-0.06$\\
		\addlinespace
		Gemma 3 4B & 1 & 0.83 & 0.58 & 0.02 & $-0.06$ & -- & $0.00$ & $0.00$ & $-0.63$ & -- & $-1.12$ & $+4.38$\\
		& 2 & 0.77 & 0.83 & 0.00 & $-0.91$ & -- & $0.00$ & $0.00$ & $+0.32$ & -- & $-0.45$ & $+0.70$\\
		& 3 & 0.98 & 0.75 & 0.00 & $-1.09$ & -- & $0.00$ & $0.00$ & $+0.98$ & -- & $+2.02$ & $+1.64$\\
		\bottomrule
	\end{tabular}
	\caption{Box task by seed. The first three columns give the fraction of items on which the answer follows the key in the fixed version at $\alpha=0$, $0.5$, and $1$. In the random version this fraction is 1.00 in every run. The other columns are changes in layers from $\alpha=0$ at $\alpha=0.5$ and $1$. A dash marks a comparison with fewer than two items.}
	\label{tab:seedbox}
\end{table*}
\begin{table*}[t]
	\centering\small
	\begin{tabular}{@{}lcccccc@{}}
		\toprule
		& \multicolumn{2}{c}{Two-person task} & \multicolumn{2}{c}{Box task, fixed} & \multicolumn{2}{c}{Box task, random}\\
		\cmidrule(lr){2-3}\cmidrule(lr){4-5}\cmidrule(l){6-7}
		Model & $\alpha=0$, target & $\alpha=1$, other & $\alpha=0$, target & $\alpha=1$, other & $\alpha=0$, target & $\alpha=1$, other\\
		\midrule
		Llama 3.2 3B & 1.00 & 0.48 & 0.97 & 0.54 & 0.92 & 0.93\\
		Llama 3.1 8B & 1.00 & 0.55 & 0.97 & 0.60 & 0.98 & 0.98\\
		Ministral 3 3B & 1.00 & 0.51 & 0.86 & 0.54 & 0.94 & 0.68\\
		Ministral 3 8B & 1.00 & 0.57 & 0.84 & 0.50 & 0.92 & 0.79\\
		Granite 4.0 Micro & 1.00 & 0.56 & 0.84 & 0.52 & 0.84 & 0.68\\
		Granite 4.0 1B & -- & -- & 0.92 & 0.49 & 0.97 & 0.95\\
		Gemma 3 4B & 1.00 & 0.53 & 0.86 & 0.53 & 0.93 & 0.93\\
		\bottomrule
	\end{tabular}
	\caption{Accuracy on auxiliary questions about the object that no auxiliary question in training asks about. At $\alpha=0$ this is the target object, and at $\alpha=1$ it is the other object. Chance is 0.50.}
	\label{tab:auxother}
\end{table*}

\end{document}